\documentclass{article}

\usepackage[dblblindworkshop,final]{neurips_2026}
\workshoptitle{Managing Agents that Manage Agents:
  Workshop on Responsible Use of Meta-Agents}

\usepackage[utf8]{inputenc} 
\usepackage[T1]{fontenc}    
\usepackage{hyperref}       
\usepackage{url}            
\usepackage{booktabs,longtable,array,calc}
\usepackage{graphicx}
\usepackage{microtype}

\usepackage{amsfonts}       
\usepackage{nicefrac}       
\usepackage{microtype}      
\usepackage{xcolor}         
\usepackage{amsmath,amssymb,amsfonts}
\usepackage{cleveref}

\title{Breadth or Depth? Toward Adaptive Search in Reflective Prompt Optimization}

\author{%
  Thinh Hung Truong \\
  Oracle, University of Melbourne \\
  \texttt{thinh.truong@unimelb.edu.au}
  \And
  Yulia Otmakhova \\
  University of Melbourne \\
  \texttt{y.otmakhova@unimelb.edu.au}
}

\begin{document}

\maketitle

\begin{abstract}
Reflective prompt optimizers combine three potential sources of improvement: generating many feedback-guided prompt candidates, carrying feedback information across rounds, and allowing later candidates to inherit earlier edits. To separate these effects, we first compare a lineage-enabled optimizer with a budget-matched \emph{root-reset} policy that generates every revision from the initial prompt. Across the benchmark settings we study, independent revisions often match lineage-enabled search, showing that inheritance is not automatically responsible for the gains of reflective prompt optimization. Independent revisions are typically sufficient when feedback is specific to individual examples or can be incorporated in a single step, whereas lineage helps when solving one stage reveals reusable feedback about the next. Across both a controlled synthetic task and real-world benchmarks, we find that this benefit comes from preserving feedback across rounds: restarting from the original prompt with all feedback revealed so far matches or outperforms continuing from the latest revision. These findings motivate an adaptive optimizer that allocates compute between parallel root revisions and sequential descendants based on early feedback. We provide a preliminary study toward that goal using a lightweight two-round probe that shows a promising signal on our task suite.
\end{abstract}

\section{Introduction}
\label{sec:introduction}

Reflective prompt optimizers improve an LLM-based system by running a prompt, inspecting its failures, and asking an LLM to propose a revision. Many optimizers retain the revisions in a candidate pool and allow a later proposal to build on an earlier one \citep{gepa,protegi,promptbreeder,evoprompt}. This creates a lineage of edits. The lineage may accumulate useful changes, but it also makes search sequential: a
descendant cannot be proposed until its parent has been generated and evaluated.

While depth is the more intuitive way to accumulate prompt edits, breadth is useful when independent revisions can expose different solutions in parallel. This creates a practical routing problem where an optimizer must choose a better strategy under a fixed budget. The ultimate goal is an optimizer that decides between these actions from early feedback rather than committing to one search strategy in advance. Before such a router can be built, however, we need to isolate what lineage contributes and identify conditions under which it helps.

We test whether edit inheritance is worth keeping by comparing two search policies within the same reflective prompt-optimization framework. Under \emph{root reset}, every proposal revises the initial prompt, producing independent one-step alternatives that can be evaluated in parallel. Under \emph{lineage-enabled search}, later proposals may instead revise earlier candidates selected for strong performance on different validation examples, allowing edits to accumulate across rounds. We implement this comparison using GEPA’s Pareto-based parent-selection procedure~\citep{gepa}, while holding the initial prompt, models, feedback, proposal budget, and evaluation schedule fixed. We revisit GEPA~\citep{gepa} as a controlled setting because while its existing ablation shows that Pareto parent selection outperforms greedy and beam selection, it does not identify whether lineage itself is beneficial compared to root reset. This paper examines whether (or when) the inheritance is necessary. 


We show that on the four tasks in GEPA's candidate-selection ablation and for both mid-tier and frontier models, the lineage-enabled policy affects held-out score only modestly (Section~\ref{sec:gepa-results}). We then test an explanation for this: lineage should matter when it carries forward task-wide information that becomes available across rounds. This intuition is confirmed by a controlled three-arm experiment that separately varies access to the cumulative feedback transcript and access to the edited parent prompt. We then test if this generalizes to less controlled settings, using real-world benchmarks with staged evaluators, and confirm with feedback controls that matching history removes the lineage advantage.

The paper is a preliminary empirical step toward adaptive breadth--depth allocation. Its central contribution is to separate the value of reflective proposal generation from the value of edit inheritance, and to identify a feedback structure under which the latter becomes important. Concretely, our contributions are:
\begin{itemize}
    
    \item A budget-matched root-reset baseline for measuring inheritance. On the four GEPA ablation tasks, lineage adds little under both model pairs.

    \item A decomposition of lineage into feedback-history and prompt-state effects. Both in a synthetic pilot and under feedback controls on real-world benchmark, cumulative feedback accounts for the observed gain, while inherited prompt state adds no consistent benefit once feedback history is matched.

    \item A two-round probe that serves as a proof of concept for adaptive routing. 
\end{itemize}

We release the code to reproduce the experiments at \url{https://github.com/joey234/breadth-or-depth}

\section{Related work}
\label{sec:related}

\paragraph{Prompt optimization.}
Prompt optimizers use several forms of search history. APE proposes and ranks
instruction candidates, while its iterative variant resamples around
high-scoring instructions \citep{ape}. OPRO conditions new proposals on a
history of previously evaluated prompts and their scores \citep{opro}.
ProTeGi converts errors on training examples into natural-language
``gradients'' and uses them to edit the current prompt \citep{protegi}.
Promptbreeder and EvoPrompt apply LLM-based mutation, and in EvoPrompt's case
crossover, to evolving populations of prompts
\citep{promptbreeder,evoprompt}. MIPROv2 instead jointly searches over
candidate instructions and demonstrations \citep{miprov2}. GEPA uses execution feedback to reflect on a candidate and selects future parents from the winners \citep{gepa}. These methods
establish that prompt search can use earlier candidates or optimization
history in several ways. Our focus is specifically on whether allowing a new
proposal to inherit the text of an earlier prompt improves reflective
optimization.

ProTeGi \citep{protegi} is the closest to our study. Its no-iteration baseline performs one
budget-matched batch of independent revisions from the initial prompt, and its iterative beam search performs
better on the tasks it studies. Our root-reset policy is conceptually similar: it also spends its proposal budget on
independent revisions of the initial prompt, using GEPA's reflective mutation procedure across matched feedback
minibatches. We therefore do not claim that flat-versus-iterative search is a new comparison. However, we are the first to ask whether iterative search always wins, and on what tasks lineage---rather than just cumulative feedback---matters.

\paragraph{Search allocation and feedback-driven iteration.}
Adaptive width--depth allocation has also been studied for inference-time reasoning, including adaptive branching tree search \citep{abmcts} and test-time compute scaling \citep{snell}. Those methods allocate compute across the reasoning steps for each individual query; here the optimized object is one shared prompt, and the relevant dependency lies between prompt candidates rather than within a single answer.
Closest to our breadth--depth framing for prompt search, \citet{zhang2026parallel} extend GEPA with batched parallel proposals, sampling multiple frontier parents and evaluating their mutations concurrently to cut wall-clock latency and improve held-out scores. Because their batched loop still evolves candidates across iterations, it complements rather than replaces our root-reset control and information-matched decomposition of feedback history versus prompt state.

Iterative refinement with model-generated feedback is well established for single answers \citep{selfrefine}, and work on self-correction shows that whether it helps depends strongly on the source and quality of the feedback \citep{kamoi}. We do not compare different feedback sources or levels of feedback quality. Instead, we hold the evaluator and feedback procedure fixed and ask whether later revisions need information carried forward from earlier rounds. Our controlled construction is analogous to the LeadingOnes benchmark in evolutionary computation \citep{leadingones}, in which later improvements become visible only after earlier ones are made. We use an ordered requirement chain, then explicitly match the information supplied to a fresh root revision and an inherited descendant. This comparison separates the value of carrying information across rounds from the value of inheriting the edited prompt itself.

\section{Method}
\label{sec:method}

\subsection{Isolating inheritance with a root-reset control}
\label{sec:contrast}

An experimental setting $c$ consists of a task, model pair, initial prompt,
evaluator, and proposal budget. Each arm $a$ gets the same total number of proposals. After each run $i$, it picks a final prompt $\hat p_{a,i}$ on validation data. We score that prompt once on a held-out test set with scores $Y$ normalized to $[0,1]$. The reported lineage advantage is the mean paired test-score difference on a fixed data split across $n$ runs:
\begin{equation}
A_c =
\frac{1}{n}\sum_{i=1}^{n}
\left[
Y(\hat p_{\mathrm{lineage},i})
-
Y(\hat p_{\mathrm{root},i})
\right],
\label{eq:advantage}
\end{equation}

Paired arms share the initial prompt, models, decoding, feedback batches, evaluator, splits, acceptance rule,
and proposal count. They differ only in the parent:

\begin{itemize}
    \item \textbf{Root-reset.} Every mutation rewrites the initial prompt $p_0$.
    \item \textbf{Lineage-enabled.} GEPA-style Pareto parent selection in three steps: for each example, the highest-scoring candidates are marked as winners; dominated candidates are removed from the union of winners; and a parent is sampled from the remaining pool with probability proportional to its win count. Descendants can then be selected as parents in later rounds.
\end{itemize}

The lineage-enabled search does not follow a single branch. It retains a pool
of candidates and selects a parent from that pool at each iteration. For
example, after producing a depth-two descendant, it may select \(p_0\) to
start a new branch while keeping the earlier descendant available for later
selection. Thus, the lineage arm can combine independent root revisions with
deeper refinement, whereas root reset generates every proposal from \(p_0\).\footnote{In our experiments, inheritance was used in nearly every run: 178 of 180
 runs produced a candidate at depth two or greater, and 165 reached
depth three or greater.}

\paragraph{Decision labels}
We use $\delta=0.05$ as a practical floor for the lineage advantage. Let $[L_c,U_c]$ denote the reported
two-sided 95\% interval for $A_c$. We label a configuration \emph{depth-positive} if $L_c>\delta$,
\emph{breadth-sufficient} if $U_c<\delta$, and \emph{inconclusive} otherwise. We call this three-way rule the
\emph{directional rule}.

\subsection{When should lineage help?}
\label{sec:mechanism}

Consider feedback with three properties. First, it is \emph{shared}: a revision learned from one example improves the common prompt across examples.
Second, it is \emph{sequentially available}: later requirements
become known only in later rounds. Third, it is \emph{unrecoverable upfront}: later requirements cannot be inferred from the initial feedback alone. 
A later descendant may benefit in two ways: it can use feedback that became available only after earlier problems were fixed, and it can retain the prompt edits that fixed those earlier problems. Its advantage over a fresh root revision may therefore come from accumulated feedback, inherited prompt state, or both.

We separate these mechanisms with a length-$D$ requirement chain. 
Every arm sees an explicit overall task description naming the possible
constraint dimensions. The exact values arrive through a fixed requirement transcript $H_t$ containing the
first $\min(t,D)$ requirements in round $t$. We compare:
\begin{itemize}
    \item \textbf{Root-local:} revise the initial prompt $p_0$ with only $H_1$ in every round;
    \item \textbf{Root-history:} revise $p_0$ with the cumulative transcript $H_t$; and
    \item \textbf{Lineage-history:} revise the selected descendant $p_{t-1}$ with the same $H_t$.
\end{itemize}

The two history arms receive exactly the same transcript in each round. We omit all other evaluator feedback from the model's reflection context, so it only gets the requirements from the fixed transcript. Let \(Y_a\) denote the held-out score of arm \(a\). We define two contrasts:
\begin{equation}
\begin{aligned}
\Delta_{\mathrm{history}}
&=
Y_{\mathrm{root\text{-}history}}
-
Y_{\mathrm{root\text{-}local}},
\\
\Delta_{\mathrm{prompt}}
&=
Y_{\mathrm{lineage\text{-}history}}
-
Y_{\mathrm{root\text{-}history}}.
\end{aligned}
\label{eq:decomposition}
\end{equation}
The first contrast measures the benefit of giving a fresh root revision all
feedback revealed in previous rounds. The second measures the additional
benefit of starting from the edited parent rather than the initial prompt when
both revisions receive the same feedback history. 


\subsection{An exploratory two-round signal}
\label{sec:probe}

To connect the empirical analysis to the longer-term goal of adaptive allocation, we ask whether a small run can predict that a task benefits from lineage. 
Our probe tests whether an optimizer can reliably measure an early performance gap between root children and descendants. The probe uses three
disjoint data roles: a feedback pool for reflections, a selection split for choosing an intermediate parent, and an evaluation split for comparing candidate ceilings.

Given $K$ proposals per batch, the probe proceeds as follows:
\begin{enumerate}
    \item Generate $K$ independent children of $p_0$. Select the best child $p_1$ on the selection split.
    \item Generate $K$ additional children of $p_0$ and $K$ children of $p_1$.
    \item On the evaluation split, compute a root ceiling $B$ and a lineage ceiling $L$:
\end{enumerate}
\begin{align}
 B &= \max Y\!\left(\{p_0,\text{round-1 children},\text{new root children}\}\right), \\
 L &= \max Y\!\left(\{p_0,\text{round-1 children},\text{lineage children}\}\right).
 \label{eq:ceilings}
\end{align}
The arms share their first $K$ proposals, so the probe generates $3K$ in total.

We record the signed raw gap,
\begin{equation}
    g=L-B
    \label{eq:raw-gap},
\end{equation}
and the fraction of remaining room for improvement that lineage can recover,

\begin{equation}
    d =
    \begin{cases}
      \dfrac{\max(0,L-B)}{1-B}, & B<1,\\[4pt]
      0, & B=1.
    \end{cases}
    \label{eq:normalized-gain}
\end{equation}

We treat a probe result as a possible lineage signal when
$g \geq \tau_g$ and $d \geq \tau_d$. We set $\tau_g=0.05$ (matching our practical-effect floor) and $\tau_d=0.15$ (requiring lineage to recover at least 15\% of the remaining performance gap left by the root arm). The second cutoff is an uncalibrated heuristic used only to filter out weak relative gains in this proof of concept. 
We require $d \ge 0.15$ so that a small gain on an already low-scoring task where most of the gap remains does not trigger a depth-positive decision.

\section{Experimental design}
\label{sec:setup}

\subsection{Tasks}

We organize the task suite around three experimental purposes (Table~\ref{tab:tasks}). First, the GEPA tasks test the central root-versus-lineage comparison. Second, two controlled tasks let us study lineage under feedback structures whose properties are known by construction.
Third, additional benchmarks test whether the same patterns appear outside these controlled settings. We divide the additional benchmarks into local-feedback tasks, where feedback is example-specific or usually usable in one revision, and shared-structure tasks, where reusable task knowledge may be revealed over several rounds.

\begin{table}[h]
\centering
\small
\begin{tabular}{
    >{\raggedright\arraybackslash}p{0.22\linewidth}
    >{\raggedright\arraybackslash}p{0.39\linewidth}
    >{\raggedright\arraybackslash}p{0.29\linewidth}}
\toprule
Group & Tasks & Role in the study \\
\midrule
GEPA reference suite
& HotpotQA; HoVer; IFBench; PUPA
& Test inheritance on the tasks used in GEPA's selection ablation \\

Controlled tasks
& Sequential word transformation; structured extraction
& Isolate the source of the gain and test the probe under known feedback structures \\

Local-feedback benchmarks
& MBPP; function calling
& Test example-specific or single-step feedback \\

Shared-structure benchmarks
& TOP-v2; MASSIVE
& Test reusable task knowledge revealed across rounds \\
\bottomrule
\end{tabular}
\caption{Task groups and their experimental roles. Dataset and evaluator
details are provided in Appendix~\ref{app:tasks}.}
\label{tab:tasks}
\end{table}

We construct two controlled tasks. The sequential word-transformation task applies \(D\) ordered rules to a list of words. Feedback reveals the rules one at a time, allowing us to separate the benefit of accumulated feedback from that of inheriting an edited prompt.
The other is a structured extraction task using short descriptions of a person's name, age, and city. Its evaluator first requires valid JSON with the correct keys and reveals field-level errors only after that requirement is met. In the \emph{guessable} variant, keys such as \texttt{initials} and \texttt{city\_upper} indicate the intended transformations. In the \emph{subtle} variant, generic keys such as \texttt{name}, \texttt{city}, and \texttt{age} hide rules such as retaining only the surname or incrementing the age, so the rules must be learned from later feedback.

The remaining tasks cover multi-hop QA (HotpotQA,~\citep{hotpot}), multi-hop fact verification (HoVer,~\citealt{hover}), instruction following (IFBench,~\citealt{ifbench}), privacy-conscious response generation (PUPA,~\citealt{pupa}), program synthesis (MBPP,~\citealt{mbpp}), function calling (GLAIVE,~\citealt{glaive_function_calling_v2}), semantic parsing (TOP-v2,~\citealt{topv2}), and hierarchical intent classification (MASSIVE,~\citealt{massive}). 
Appendix~\ref{app:tasks} provides the complete task constructions, data
sources, scoring rules, and feedback stages.

\subsection{Models and configurations}

Our primary mid-tier configuration uses \texttt{deepseek-v4-flash-0731} as the task model and \texttt{deepseek-v4-pro-0813} as the reflector. We repeat each comparison with a frontier-tier configuration using \texttt{gpt-5.6-luna} as the task model and \texttt{gpt-5.6-terra} as the reflector. Model identifiers, decoding settings, and provider details are given in Appendix~\ref{app:models}.

The GEPA reference-suite comparisons use six proposal iterations per arm; the remaining two-arm comparisons use eight. All use feedback minibatches of three examples and $n=10$ paired runs per model tier. Final prompts are selected using validation data and evaluated once on 100 held-out test examples. The test data are never used to generate feedback or select prompts. We report mean paired test-score differences with two-sided 95\% paired-$t$ intervals (Appendix~\ref{app:statistics}).

The information-matched word-transformation experiment (\Cref{sec:mechanism-results}) follows a separate protocol. Each arm generates $K=8$ proposals per round for $R=D$ rounds. Every run uses disjoint panels of 12 training, 12 parent-selection, 12 validation, and 20 test examples. Within each cell, all arms use the same data, minibatch schedule, models, decoding settings, proposal budget, and overall task description.

\section{Results}
\label{sec:results}

\subsection{Lineage adds little on the motivating GEPA tasks}
\label{sec:gepa-results}

Across the four tasks that motivate our comparison, lineage shows no consistent advantage over independent
root revisions (Table~\ref{tab:gepa}). No task is depth-positive for either model pair, and the average
advantage is small: $+0.018$ for the mid tier and $+0.010$ for the frontier tier. Individual effects also
vary in sign and precision. For example, HotpotQA is effectively tied under both tiers, whereas PUPA has a
positive but wide interval for the mid-tier pair. Overall this pattern shows that inheritance does not have reliable gains on these tasks.

\begin{table}[h]
\centering
\small
\begin{tabular}{lcc}
\toprule
Task & DeepSeek-V4  $A_c$ [95\% CI] & GPT-5.6  $A_c$ [95\% CI] \\
\midrule
HotpotQA & $-0.002$ $[-0.019,+0.015]$ & $+0.008$ $[+0.000,+0.016]$ \\
HoVer    & $+0.011$ $[-0.020,+0.042]$ & $+0.030$ $[-0.014,+0.074]$ \\
IFBench  & $+0.015$ $[-0.025,+0.054]$ & $-0.019$ $[-0.053,+0.016]$ \\
PUPA     & $+0.047$ $[-0.023,+0.117]$ & $+0.020$ $[+0.002,+0.037]$ \\
\midrule
Mean & $+0.018$ & $+0.010$ \\
\bottomrule
\end{tabular}
\caption{Lineage advantage on the GEPA selection-ablation tasks. Each cell is the mean paired test-score difference over $n=10$ runs with a 95\% interval. No cell is depth-positive under the $+0.05$ rule.}
\label{tab:gepa}
\end{table}

The same near-zero pattern appears when we use GEPA's stricter rule of keeping only proposals that improve on the feedback examples: the four-task means become $-0.006$ and $+0.002$ for the two model pairs (Appendix~\ref{app:statistics}).

\subsection{Cumulative feedback explains controlled-task gains}
\label{sec:mechanism-results}

We run the three-arm decomposition (\Cref{sec:mechanism}) on the sequential word-transformation task to test whether lineage gains come from cumulative feedback or from retaining an edited prompt. The task applies $D \in \{1, 2, 3, 4\}$ equally weighted rules to an ordered word list: convert all words to uppercase, reverse the word order, append \texttt{END}, and prepend \texttt{BEGIN}.

The results are consistent across the two model configurations (Table~\ref{tab:info-matched-chain}). All arms solve the task when $D=1$. As more requirements are introduced, however, root-local remains limited by the first requirement, whereas both history arms approach the maximum score. At $D=4$, root-local sees only the uppercase rule and scores approximately $0.25$. The history arms also receive the reverse-order, \texttt{END}, and \texttt{BEGIN} requirements and score approximately $1.0$. Carrying the feedback history therefore improves performance by about $0.74$ for both model configurations. 

\begin{table}[t]
\centering
\small
\textbf{DeepSeek-V4}\\[3pt]
\begin{tabular}{clcc}
\toprule
$D$ & Local / history / lineage & $\Delta_{\mathrm{history}}$ [95\% CI] & $\Delta_{\mathrm{prompt}}$ [95\% CI] \\
\midrule
1 & $1.00/1.00/1.00$ & $+.000$ $[+.000,+.000]$ & $+.000$ $[+.000,+.000]$ \\
2 & $.500/.960/.860$ & $+.460$ $[+.399,+.521]$ & $-.100$ $[-.375,+.175]$ \\
3 & $.400/.943/.937$ & $+.543$ $[+.407,+.679]$ & $-.007$ $[-.086,+.073]$ \\
4 & $.258/.998/.995$ & $+.740$ $[+.710,+.770]$ & $-.003$ $[-.015,+.010]$ \\
\bottomrule
\end{tabular}

\par\medskip
\textbf{GPT-5.6}\\[3pt]
\begin{tabular}{clcc}
\toprule
$D$ & Local / history / lineage & $\Delta_{\mathrm{history}}$ [95\% CI] & $\Delta_{\mathrm{prompt}}$ [95\% CI] \\
\midrule
1 & $1.00/1.00/1.00$ & $+.000$ $[+.000,+.000]$ & $+.000$ $[+.000,+.000]$ \\
2 & $.500/.985/.990$ & $+.485$ $[+.457,+.513]$ & $+.005$ $[-.029,+.039]$ \\
3 & $.333/.987/.997$ & $+.653$ $[+.636,+.671]$ & $+.010$ $[-.014,+.034]$ \\
4 & $.250/1.00/.998$ & $+.750$ $[+.750,+.750]$ & $-.003$ $[-.009,+.004]$ \\
\bottomrule
\end{tabular}
\caption{Information-matched requirement chain with an explicit task description ($n=5$ paired runs).
``Local,'' ``history,'' and ``lineage'' denote root-local, root-history, and lineage-history.}
\label{tab:info-matched-chain}
\end{table}

Once the two history arms receive the same information, no consistent additional benefit from retaining the edited parent is observed in this controlled task. Both history arms operate near the score ceiling, leaving little room to detect small gains, and DeepSeek-V4's wide intervals at $D=2$ and $D=3$ still span positive values above $+0.05$ (despite a mean drop of $-0.10$ at $D=2$). In the full-specification control, where all exact requirements are available from the first round, root-history and lineage-history likewise perform near the ceiling (Appendix~\ref{app:controlled-diagnostics}). Both conditions point to the same conclusion for this construction: the gain comes from carrying newly revealed feedback across rounds rather than from keeping the edited prompt.

\subsection{Reusable feedback drives lineage gains on real-world benchmarks}
\label{sec:real-results}

For local-feedback benchmarks, we also observed the same pattern of the controlled experiment (Table~\ref{tab:real-boundary}). Lineage adds little on MBPP, where failures are specific to individual programs, or on function calling, where the required call format can usually be learned in one revision. Across these two tasks, the mean lineage advantage ranges from $-0.002$ to $+0.028$. By contrast, structured extraction, TOP-v2, and MASSIVE reveal later task-wide feedback \textit{only after} earlier requirements pass. On these three tasks, mean lineage advantage jumps to $+0.16$--$+0.25$ across both model tiers.

\begin{table}[h]
\centering
\small
\begin{tabular}{>{\raggedright\arraybackslash}p{0.19\linewidth}
                >{\raggedright\arraybackslash}p{0.36\linewidth}
                >{\raggedright\arraybackslash}p{0.31\linewidth}}
\toprule
Task & Feedback revealed during optimization
& Mean held-out lineage advantage \(A_c\)  \\
\midrule
MBPP
& Test failures specific to each program
& Near zero: \(+0.017\) (mid), \(-0.002\) (frontier) \\

Function calling
& Shared calling protocol, typically learned in one revision
& Near zero: \(-0.001\) (mid), \(+0.028\) (frontier) \\

Structured extraction
& Shared field rules revealed sequentially
& \(\mathbf{+0.250}\) (both tiers) \\

TOP-v2
& Shared format, intent, and slot rules revealed sequentially
& \(\mathbf{+0.217}\) (mid), \(\mathbf{+0.163}\) (frontier) \\

MASSIVE
& Shared format, scenario, and intent rules revealed sequentially
& \(\mathbf{+0.207}\) (mid), \(\mathbf{+0.169}\) (frontier) \\
\bottomrule
\end{tabular}
\caption{Representative staged vs non-staged tasks ($n=10$ paired replicates). \textbf{Bold}: depth-positive under the $+0.05$ rule.}
\label{tab:real-boundary}
\end{table}

The structured extraction task illustrates this. Before an output is in valid JSON format with the required keys, the evaluator reports only the formatting requirement. Once that stage is satisfied, it reveals field-level corrections, such as the rule that the output should report the person's age in the following year. Because this rule applies across examples, a descendant can incorporate it while retaining what was learned about the output format. A fresh root revision receives feedback only from its current round and therefore cannot use a correction discovered earlier unless it independently discovers it again.

TOP-v2 and MASSIVE expose similar sequences of reusable feedback. In TOP-v2, the evaluator progresses from tree format to top-level intent, slot labels, and exact structure. In MASSIVE, it progresses from output format to coarse scenario and fine-grained intent. 

Across the tasks, larger lineage gains appear when progress exposes additional reusable information that can be carried into later rounds. This is an empirical pattern rather than a general decision rule, but it identifies the feedback property that a future adaptive search policy would need to detect.

\paragraph{Matching feedback history removes the lineage advantage}
\label{sec:feedback-controls}

Because both evaluators reveal later corrections only after earlier checks pass, lineage could help by retaining useful edits, gaining access to later corrections, or both. To separate these effects on the same TOP-v2 and MASSIVE subsets, we run ten fresh paired mid-tier seeds with nine usable proposals per arm and unchanged scoring  under three feedback conditions:

\begin{itemize}
    \item {First-failure feedback:} This is the feedback rule used by our original staged evaluator where each policy receives feedback on the first failed check for each example in its current training batch.
    \item {Complete current-example feedback:} Each policy receives all target information for the current batch. Earlier batches are not included.
    \item {Matched reference history:} Both policies receive the same cumulative inputs, outputs, and corrections collected by the lineage arm. Only the parent prompt differs in their reflection inputs.
\end{itemize}

\begin{table}[t]
\centering
\footnotesize
\setlength{\tabcolsep}{3pt}
\begin{tabular}{llcc}
\toprule
Task & Reflection feedback & $A_c$ [95\% CI] \\
\midrule
MASSIVE & First failure & $+0.156$ $[+0.102,+0.209]$ \\
& Complete current & $+0.065$ $[+0.030,+0.100]$ \\
& Matched history & $-0.020$ $[-0.066,+0.025]$ \\
\midrule
TOP-v2 & First failure & $+0.274$ $[+0.225,+0.324]$ \\
& Complete current & $+0.110$ $[+0.061,+0.159]$ \\
& Matched history & $-0.060$ $[-0.094,-0.026]$ \\
\bottomrule
\end{tabular}
\caption{{Mean paired lineage advantage $A_c$, using the same evaluator scores as the earlier comparisons, with descriptive paired-$t$ 95\% intervals across ten mid-tier seeds. Protocol details and absolute scores in Appendix~\ref{app:feedback-controls}.}}
\label{tab:feedback-controls}
\end{table}

Lineage advantage depends strongly on what feedback is available during revision (Table~\ref{tab:feedback-controls}). Supplying all targets for the current batch cuts $A_c$ from $+0.274$ to $+0.110$ on TOP-v2 and from $+0.156$ to $+0.065$ on MASSIVE, showing that the first-failure gains partly reflect withheld later corrections. Lineage still holds a positive mean advantage under complete current-example feedback, which omits lessons from earlier batches.

Once both policies receive the same accumulated feedback history, however, mean $A_c$ turns negative on both tasks. Given the history collected by lineage, root reset achieves higher mean scores while starting every revision from the initial prompt—confirming that accumulated feedback can be reused without inheriting earlier prompt edits.

\subsection{Toward adaptive routing: an early two-round probe correlates with full-run lineage advantage}
\label{sec:probe-results}

\begin{figure}[!htbp]
\centering
\includegraphics[width=0.9\linewidth]{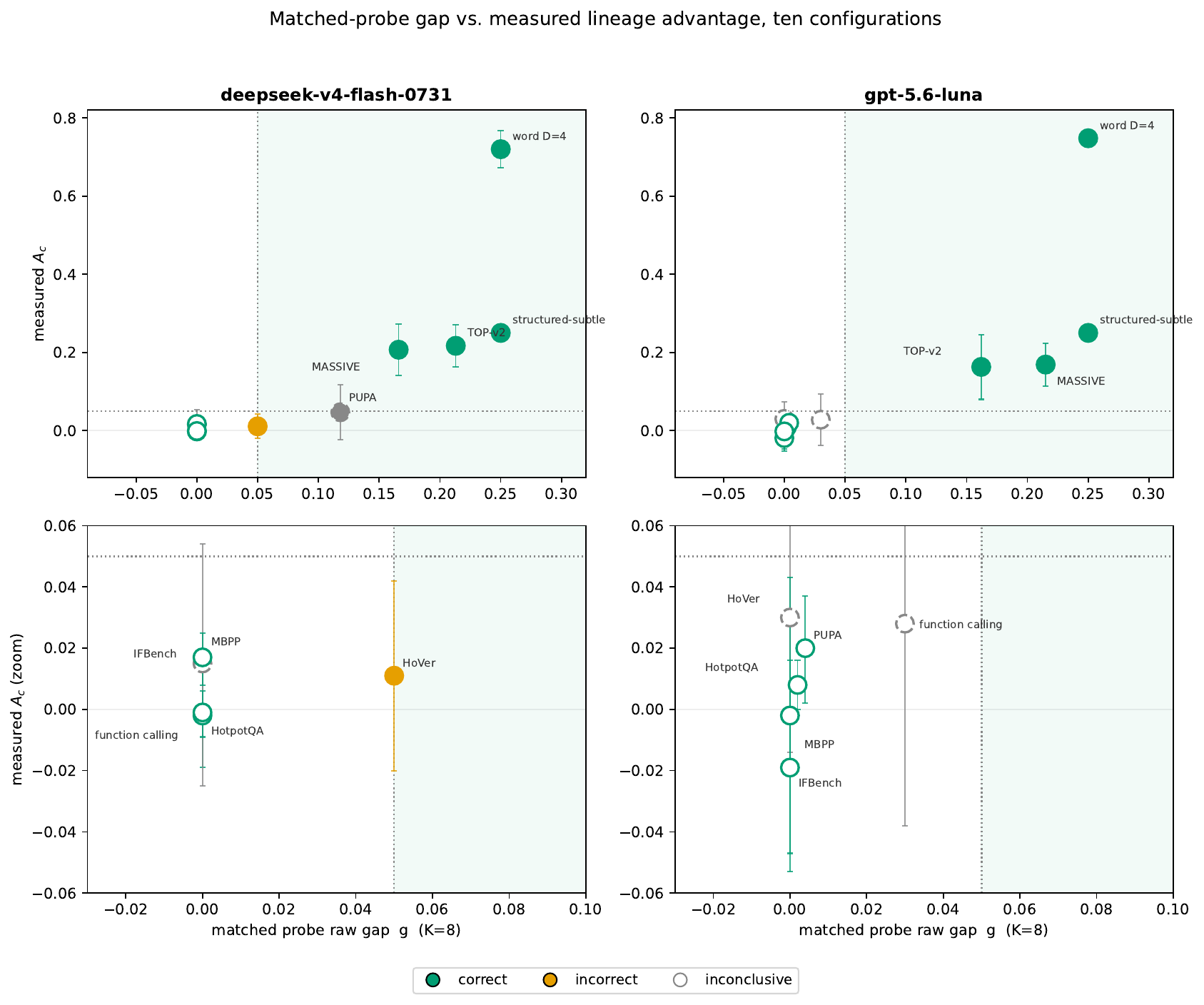}
\caption{Matched-probe gap $g$ versus measured lineage advantage $A_c$ (95\% CI). Benchmark $A_c$ estimates use $n=10$ paired runs, while the word-task contrast uses $n=5$; each $g$ is one $K=8$
matched-probe run. The bottom row zooms the near-origin cluster. The shaded band marks only $\tau_g=0.05$. Filled markers are the illustrative depth-positive tasks ($g\geq\tau_g$ and $d\geq\tau_d=0.15$); hollow markers are breadth. Green is agreement with the $A_c$ interval, orange disagreement, and dashed gray an inconclusive interval.}
\label{fig:scatter}
\end{figure}

We next ask whether a small early comparison could indicate when lineage will be useful. Across the ten tasks, the two-round probe gap $g$ (\Cref{sec:probe}) is positively associated with the lineage advantage measured by the full optimizer (Figure~\ref{fig:scatter}). Pearson correlation is $0.79$ for both model tiers. Under the mid tier, structured extraction, TOP-v2, MASSIVE, and the word transformation task are depth-positive, while HotpotQA, HoVer, MBPP, and function calling favor breadth. The probe agrees on seven of these eight, with HoVer as the only disagreement. Under the frontier tier, structured extraction, TOP-v2, MASSIVE, and the word transformation task favor depth, while HotpotQA, IFBench, PUPA, and MBPP favor breadth; the probe agrees on all eight. The remaining comparisons (IFBench and PUPA for the mid tier, and HoVer and function calling for the frontier tier) are inconclusive.

We use MASSIVE benchmark as an example of the probe signal. 
Under mid tier, the matched root branch reaches $0.619$, while the descendant branch
reaches $0.785$, giving $g=+0.166$ and $d=0.436$, with similar pattern in the frontier models. These early depth decisions align with the full-optimizer lineage advantages of $+0.207$ and $+0.169$, respectively. 
We also observe the same positive signal for TOP-v2  ($g=+0.213$ and $+0.162$ versus $A_c=+0.217$ and $+0.163$ across the two tiers). 
In both cases, the probe detects a benefit from continued refinement after only two rounds, before running the complete optimization. 
Most tasks with little measured lineage advantage instead remain near the threshold line. Mid-tier HoVer is the only disagreement among configurations with a conclusive routing classification. Its full-optimizer interval lies entirely below the $+0.05$ threshold and therefore favors breadth, whereas the probe prefers depth.

At its current scale, the probe is not yet a cost-saving routing method. At $K=8$, one probe run generates 24 proposals: 8 shared first-round revisions, 8 additional root revisions, and 8 descendants, together with the evaluations needed to compare them. That costs approximately as much as a small root-versus-lineage comparison. Instead, it suggests that early root-versus-descendant behavior can reveal which search direction will be more productive. Turning this observation into an adaptive controller would require testing the decision rule on new tasks, repeating the probe, and showing that the optimization cost avoided by routing exceeds the cost of the probe itself.

\section{Discussion}
\label{sec:discussion}

The controlled comparison separates two benefits often bundled together in iterative prompt optimization: generating diverse reflective proposals and allowing those proposals to inherit from one another. On the four GEPA ablation tasks studied here, inheritance adds little relative to matched root-reset revision. This result does not imply that reflective prompt revision is ineffective. Both policies optimize the initial prompt: root reset generates independent revisions of it, while lineage additionally allows later proposals to revise earlier candidates. Our comparison therefore measures the additional benefit of inheritance, not the total benefit of prompt optimization. For example, root reset and lineage could both substantially outperform the initial prompt while performing similarly to each other. 

The three-arm word transformation experiment clarifies the source of lineage gain. On the controlled chain, the gain appears when later requirements are carried forward, but disappears when a fresh root revision receives the same transcript, showing that inherited prompt text itself supplies no consistent additional benefit. The depth-positive tasks show that depth should not be dismissed outright: lineage is one practical way to preserve information that becomes available only after earlier stages succeed. The results therefore suggest that lineage should add little when feedback is specific to individual examples, when all shared requirements are available from the beginning, or when they can be inferred in one revision.

The feedback-control experiment shows that feedback access helps explain lineage's gains on TOP-v2 and MASSIVE. Giving both policies all target information for the current batch reduces $A_c$, but this feedback still covers only the current batch. When both policies instead receive the same history collected by lineage, root reset has higher mean scores on both tasks, although MASSIVE's interval includes zero. Thus, a fresh root revision can use accumulated feedback without inheriting earlier prompt edits.
We expect lineage to be most useful when satisfying an early requirement unlocks feedback about a later requirement, so what is learned must be accumulated across multiple revisions.

These findings suggest a route from diagnosis to adaptive search. An adaptive optimizer could choose between two actions: extending a lineage or resetting to the root.
It could initially try both and then devote more proposals to the choice that continues to produce useful improvements. 
The two-round probe is a preliminary offline version of that comparison: while it does not yet solve the routing problem, it shows that early differences between independent root revisions and inherited revisions are associated with the lineage advantage observed after full optimization. 

\section{Conclusion}
\label{sec:conclusion}

Reflective prompt optimizers bundle diverse revision, information accumulated across rounds, and inheritance of earlier edits. Our root-reset comparison shows that inheritance is not automatically responsible for the gains of reflective search: it adds little on the four tasks from GEPA's selection ablation. The controlled decomposition further shows that cumulative requirements recover the gain even when each revision resets to the root; once information is matched, inherited prompt state adds no consistent benefit in this pilot. This changes only when later edits depend on earlier ones: across our benchmarks, lineage mainly helps by carrying shared task knowledge across stages.

This study is a preliminary step toward an optimizer that chooses breadth or depth rather than fixing that choice in advance. The experiments identify what such a controller should try to detect, and the two-round probe suggests that the signal may be observable early. Establishing stability and integrating the comparison into an online allocation policy remain future work. Root-reset is a parallelizable control that future work in prompt optimizer should include in their ablation.

\section{Limitations}
\label{sec:limitations}

Our findings are bounded by the scale and budget of the experiments. The primary comparisons use short search budgets (six proposals per arm on the GEPA suite and eight on the additional benchmarks), so our conclusion that lineage adds little is tied to these evaluated budgets and configurations; relative advantages may shift under longer optimization. In addition, the benchmark optimizer accepts every proposal, revises only a single prompt rather than a multi-component program, and matches proposal and evaluation counts rather than tokens, cost, or latency. For the two-round probe, each configuration uses a single run whose branch ceilings are selected and compared on the same 20-example panel, so agreement counts do not establish repeat-run stability or held-out routing performance (Appendices~\ref{app:probe-spread} and~\ref{app:probe-validation}). Finally, configurations use up to 10 optimizer runs, so all intervals and cross-task probe counts are descriptive rather than confirmatory, and several model--task effects remain inconclusive (Appendix~\ref{app:statistics}).


\section*{Responsible-use statement}

This work is an empirical study conducted on benchmark tasks. It does not introduce or deploy an autonomous
prompt-optimization system. The exploratory diagnostic is evaluated only as an offline analysis and is not
presented as a deployment-ready routing method.

\bibliographystyle{plainnat}
\bibliography{references}

\appendix
\section{Experimental details}
\label{app:experimental-details}

\subsection{Models and optimizer settings}
\label{app:models}

Table~\ref{tab:model-configs} lists the model endpoints used in the experiments.
The mid-tier configuration calls DeepSeek models through OpenRouter, and the
frontier-tier configuration calls GPT-5.6 models through the OpenAI API. Within
each experiment, all paired arms use the same models and decoding settings.

For the full optimizer comparisons and the three-arm word experiment, the
DeepSeek task model runs without reasoning and the reflector uses low reasoning
effort. The GPT-5.6 task model uses minimal reasoning effort and the reflector
uses low effort in the full optimizer; both use low effort in the three-arm word
experiment. In the two-round probe, GPT-5.6 uses minimal effort for both task
execution and reflection, while DeepSeek reasoning is disabled for both.
Temperature settings apply only to the DeepSeek configuration because the
GPT-5.6 endpoints do not accept a temperature parameter.

\begin{table}[h]
\centering
\small
\resizebox{0.7\linewidth}{!}{%
\begin{tabular}{lll}
\toprule
Configuration & Task model & Reflection model \\
\midrule
Mid tier & \texttt{deepseek-v4-flash-0731} & \texttt{deepseek-v4-pro-0813} \\
Frontier tier & \texttt{gpt-5.6-luna} & \texttt{gpt-5.6-terra} \\
\bottomrule
\end{tabular}
}
\caption{Model configurations used throughout the study.}
\label{tab:model-configs}
\end{table}

\begin{table}[h]
\centering
\small
\resizebox{\linewidth}{!}{%
\begin{tabular}{lccccccc}
\toprule
Experiment & Task temp. & Task max tok. & Reflect temp. & Reflect max tok. & Rounds & Minibatch & Data panels \\
\midrule
GEPA reference suite & 0.0 & 50{,}000 & 1.0 & 8{,}000 & 6 & 3 & 20/20/100 \\
Additional benchmark comparison & 0.0 & 50{,}000 & 1.0 & 8{,}000 & 8 & 3 & 12/12/100 \\
Three-arm word task ($K=8$) & 0.0 & 50{,}000 & 1.0 & 16{,}000 & $D$ & 3 & 12/12/12/20 \\
Two-round probe ($K=8$) & 0.0 & task-specific & 1.0 & 1{,}200$^\P$ & 2 & 4 & 20/20/20 \\
\bottomrule
\end{tabular}
}
\caption{Experimental settings. The data panels are train/validation/test for
the full benchmark comparisons; train/selection/validation/test for the
three-arm word task; and feedback/selection/evaluation for the probe.}
\label{tab:exp-configs}
\end{table}

The primary full-optimizer comparisons keep every generated proposal. This
accept-all design isolates the effect of parent choice: root reset and lineage
receive the same proposal budget, and a proposal cannot disappear from one arm
only because it fails an acceptance test. The GEPA reference tasks use six proposal rounds per arm; the other benchmark tasks use eight. Each comparison
has $n=10$ paired runs per model tier. Within a pair, the two arms share the initial prompt, data split, models, decoding settings, feedback minibatches, and proposal count. The GEPA reference suite uses a fixed split across paired runs; the additional benchmarks use run-specific splits, always shared by the two arms in a pair. The final prompt is selected on validation data and then
evaluated on 100 held-out test examples; test data are not used to generate
feedback or select prompts. Supplementary
experiments repeat selected comparisons using GEPA's stricter acceptance rule,
which retains a proposal only when it improves performance on the feedback
minibatch.

The two-round probe uses 20 feedback examples and a separate 40-example
development panel. The first 20 development examples select the first-round
parent, and the remaining 20 compare the root and descendant branches. Feedback
generation, parent selection, and branch comparison therefore use disjoint
examples. Under the frontier tier, task and reflection completions have budgets
of at least 4,000 tokens. Under the mid tier, HotpotQA, HoVer, IFBench, PUPA,
and structured extraction use a 256-token task limit; MBPP, function
calling, TOP-v2, MASSIVE, and the $D=4$ word task use 4,000 tokens. DeepSeek
reflection uses 1,200 tokens. The different task-completion limits should be
kept in mind when comparing probe values across tasks.

The full benchmark optimizer uses GEPA's default instruction-proposal template,
which presents the reflector with the current instruction and a minibatch of
inputs, outputs, and evaluator feedback. The two-round probe uses a separate,
fixed GEPA-style prompt containing the same kinds of information; outputs are
truncated to 120 characters and feedback to 160 characters. The three-arm word
experiment uses a task-specific template that presents the overall task, the
current prompt, a fixed requirement transcript, and example outputs without the
evaluator's native feedback. That template is identical across its three arms;
only the parent prompt and assigned transcript differ.

\subsection{Tasks and evaluators}
\label{app:tasks}

All evaluators return scores in $[0,1]$. We first describe the two tasks created
for controlled analysis, followed by the GEPA reference suite and the additional
benchmarks.

\paragraph{Controlled tasks.}

\textit{Sequential word transformation.}
The task applies the first $D$ rules from an ordered sequence of four
requirements: convert every word to uppercase, reverse the word order, append
\texttt{END}, and prepend \texttt{BEGIN}. The score is the fraction of the $D$
requirements satisfied.

Every input states that the task transforms an ordered word list and may involve
letter case, word order, and boundary markers, but it does not reveal the exact
rules. In the \emph{explicit-overall} condition, the exact rules are supplied
through the assigned transcript. Root-local receives only the first rule in
every round. Root-history and lineage-history receive the same cumulative
transcript: the first rule in round one, the first two rules in round two, and
so on. Root-history always revises the initial prompt, whereas lineage-history
revises the best prompt retained from the preceding lineage. This comparison
separates the value of cumulative feedback from the additional value of
retaining an edited parent. In the \emph{full-specification} control, all exact
rules are available from the first round.

Each arm generates $K=8$ proposals per round for $R=D$ rounds. Each paired run
uses disjoint training, parent-selection, validation, and test panels containing
12, 12, 12, and 20 examples. The explicit-overall condition uses $n=5$ paired
runs for $D=1,2,3,4$. The full-specification control uses
$n=5$ paired runs for every value of $D$.

\textit{Structured extraction.}
This task provides a less stylized example of staged feedback. Each input is a
short description containing a person's name, age, and city, and the required
output is a JSON object with three specified keys. An invalid object or an
object missing a required key scores zero and receives only format-and-key
feedback. Once the object has the required structure, it receives $0.25$ for
valid JSON and $0.25$ for each correct field. The evaluator then reports only
the first incorrect field and its expected value.

The variants differ in whether the key names reveal the intended field
transformations. In the \emph{guessable} variant, keys such as
\texttt{initials}, \texttt{age\_group}, and \texttt{city\_upper} suggest the
required values. In the \emph{subtle} variant, the generic keys
\texttt{name}, \texttt{city}, and \texttt{age} do not reveal that the evaluator
expects only the surname, a title-cased city, and the person's age in the
following year. The subtle variant is used in the full root-versus-lineage
comparison and in the main probe analysis. The guessable variant is used only
as a probe control in Appendix~\ref{app:probe-validation}.

\paragraph{GEPA reference suite.}
We use HotpotQA, HoVer, IFBench, and PUPA, the four non-mathematical tasks in
GEPA's candidate-selection ablation \citep{gepa}. The HotpotQA task uses hard
multi-hop questions and scores the extracted answer using token-level F1
\citep{hotpot}. The HoVer task uses balanced two-hop claims and exact-match
accuracy for \texttt{SUPPORTED} and \texttt{NOT\_SUPPORTED} labels
\citep{hover}. For both tasks, BM25 retrieves the top five passages from a
task-local corpus before the task model answers or verifies the claim.

IFBench uses its official automatic verifiers and scores the fraction of an
example's constraints satisfied; language-specific constraints are excluded
\citep{ifbench}. For PUPA, we follow the privacy-conscious delegation setting
\citep{pupa}. Its score is the product of response quality and privacy. Privacy
is one minus the fraction of annotated personal-information units reproduced
verbatim. Response quality is judged against the reference answer on a scale
from zero to one by \texttt{qwen3-30b-a3b-instruct-2507} at temperature zero.

\paragraph{Local-feedback benchmarks.}
MBPP uses the 257-problem sanitized split and execution-based evaluation
\citep{mbpp}. A program that parses receives $0.30$, and the remaining $0.70$
is determined by the fraction of tests passed. A syntax error yields only a
syntax message; a runtime failure yields the runtime error; and an executable
but incorrect program receives the first failing test. Programs run in isolated
subprocesses with an eight-second timeout.

The function-calling task is constructed from
\texttt{glaive-function-calling-v2} \citep{glaive_function_calling_v2}. The
evaluator checks, in order, whether the response is a valid JSON object with
\texttt{name} and \texttt{arguments}, whether the function name is correct, and
whether the argument values are correct. These stages contribute $0.34$,
$0.33$, and $0.33$ to the score. Feedback reports only the first failed stage.
Although the evaluator is staged, the required call format can usually be
learned in one revision, while the remaining errors are mainly specific to
individual calls.

\paragraph{Shared-structure benchmarks.}
TOP-v2 uses the alarm domain and requires a bracketed semantic parse
\citep{topv2}. Its evaluator checks valid tree structure, the top-level intent,
the set of slot labels, and the complete normalized parse. These stages score
$0$, $0.25$, $0.50$, $0.75$, or $1.0$, and feedback reports only the first
unsatisfied stage.

MASSIVE uses the English portion of
\texttt{mteb/amazon\_massive\_intent}, restricted to the alarm, weather, and
calendar scenarios \citep{massive}. A response must give a coarse scenario and
a fine-grained intent in the form
\texttt{scenario / scenario\_action}. The evaluator checks the output format,
scenario, and intent in order, producing scores of $0$, $0.34$, $0.67$, or
$1.0$. Feedback reports only the first unsatisfied stage. TOP-v2 and MASSIVE
therefore reveal task-wide format and label information over successive rounds.

\paragraph{Run-inclusion criteria.}
All full benchmark comparisons require matched proposal and evaluation counts
between the paired arms. A paired run is excluded if more than $15\%$ of task
model responses in either arm are empty during optimization or test evaluation.
For the GEPA reference suite, the initial prompt's development score in each arm
must also exceed $0.15$ for IFBench and HoVer and $0.05$ for HotpotQA and PUPA.
Because this score criterion depends on observed performance, estimates for
these tasks are conditional on passing the filter and may be subject to
selection bias (Section~\ref{sec:limitations}).

The sequential word task uses structural matching and the same empty-response validity threshold, but no run is removed based on how well a prompt learns a visible or unrevealed rule. All paired runs reported in the paper are retained; however, pre-filter attempt and exclusion counts were not logged in the original benchmark archive (unlike the feedback-control follow-up, where all 23 unsuccessful or superseded attempts are tracked in Appendix~\ref{app:feedback-controls}).

\subsection{Detailed benchmark results}
\label{app:real-results}

Table~\ref{tab:boundary-details} gives the intervals omitted from the main-text
summary. The accept-all comparisons use $n=10$ paired runs. The
strict-improvement results for structured extraction reproduce its accept-all
effect, although they use only $n=3$ paired runs. The MASSIVE
strict-improvement estimates point in the same direction as the primary
results, but their intervals cross the $+0.05$ practical threshold and are
treated as descriptive.

\begin{table}[h]
\centering
\small
\begin{tabular}{llll}
\toprule
Task & Tier & Acceptance & $A_c$ [95\% CI] \\
\midrule
MBPP & mid & accept all & $+0.017$ $[+0.008,+0.025]$ \\
MBPP & frontier & accept all & $-0.002$ $[-0.047,+0.043]$ \\
Function calling & mid & accept all & $-0.001$ $[-0.009,+0.006]$ \\
Function calling & frontier & accept all & $+0.028$ $[-0.038,+0.094]$ \\
\midrule
Structured extraction$^\S$ & mid & accept all & $+0.250$ $[+0.250,+0.250]$ \\
Structured extraction$^\S$ & frontier & accept all & $+0.250$ $[+0.250,+0.250]$ \\
Structured extraction$^{\S\ddagger}$ & mid & strict improvement & $+0.250$ $[+0.250,+0.250]$ \\
Structured extraction$^{\S\ddagger}$ & frontier & strict improvement & $+0.250$ $[+0.250,+0.250]$ \\
\midrule
TOP-v2 & mid & accept all & $+0.217$ $[+0.163,+0.271]$ \\
TOP-v2 & frontier & accept all & $+0.163$ $[+0.080,+0.246]$ \\
\midrule
MASSIVE & mid & accept all & $+0.207$ $[+0.142,+0.273]$ \\
MASSIVE$^\ddagger$ & mid & strict improvement & $+0.132$ $[+0.014,+0.250]$ \\
MASSIVE & frontier & accept all & $+0.169$ $[+0.114,+0.224]$ \\
MASSIVE$^\ddagger$ & frontier & strict improvement & $+0.145$ $[-0.068,+0.358]$ \\
\bottomrule
\end{tabular}
\caption{Paired optimizer results on the additional benchmark tasks. All test
sets contain 100 examples. Accept-all rows use $n=10$ paired runs.
$^\ddagger$Supplementary strict-improvement result with $n=3$ paired runs.
$^\S$Every paired run scores $0.75$ under root reset and $1.0$ under lineage,
so the paired difference and its interval are exactly $+0.250$.}
\label{tab:boundary-details}
\end{table}

On TOP-v2, the mean root-reset score is $0.347$ under the mid tier and $0.488$
under the frontier tier; lineage raises these scores by $+0.217$ and $+0.163$,
respectively. The selected TOP-v2 prompts have maximum ancestry depths from four
to eight. On MASSIVE, the selected prompts have maximum depths from four to
nine. These depths describe the paths selected during search; they do not show
that every intermediate edit was necessary.

\section{Controlled-task diagnostics and full-specification control}
\label{app:controlled-diagnostics}

The task description tells every arm that it must transform an ordered word
list and that the transformation may involve case, order, and boundary markers;
it never presents only a bare ``\texttt{Transform:}'' instruction. The exact
rule values remain controlled by the assigned transcript. We verify that
root-history and lineage-history receive exactly the same transcript in each round, that native
evaluator feedback does not enter the reflection context, that proposal counts
match, that data roles do not overlap within a paired run, and that every arm
receives the same overall task description.

Checks of whether the model follows visible rules or infers unrevealed rules are
diagnostic rather than exclusion criteria. For example, one mid-tier $D=3$
root-local run scores $0.60$ after inferring part of an unrevealed rule; it
remains in Table~\ref{tab:info-matched-chain}. Likewise, a hand-written prompt
that states every rule is used as a competence check, but its score does not
determine whether a run is retained. This avoids selecting results according to
the behavior the experiment is intended to measure.

Table~\ref{tab:full-spec-chain} reports the full-specification control. Because
root-local and root-history have the same parent and receive all rules from the
first round in this condition, they are identical by design. The remaining
comparison asks whether retaining an edited parent helps when both strategies
have complete information. Both approaches are near the ceiling, and every
paired interval for $\Delta_{\mathrm{prompt}}$ includes zero.

\begin{table}[h]
\centering
\small
\begin{tabular}{cllcll}
\toprule
& \multicolumn{2}{c}{DeepSeek-V4 (mid)} && \multicolumn{2}{c}{GPT-5.6 (frontier)} \\
\cmidrule(lr){2-3}\cmidrule(lr){5-6}
$D$ & History / lineage & $\Delta_{\mathrm{prompt}}$ [95\% CI] && History / lineage & $\Delta_{\mathrm{prompt}}$ [95\% CI] \\
\midrule
1 & $.990/.990$ & $+.000$ $[-.044,+.044]$ && $1.00/1.00$ & $+.000$ $[+.000,+.000]$ \\
2 & $.960/.945$ & $-.015$ $[-.062,+.032]$ && $1.00/.990$ & $-.010$ $[-.027,+.007]$ \\
3 & $.950/.953$ & $+.003$ $[-.024,+.030]$ && $.987/.990$ & $+.003$ $[-.014,+.021]$ \\
4 & $1.00/1.00$ & $+.000$ $[+.000,+.000]$ && $.998/1.00$ & $+.003$ $[-.004,+.009]$ \\
\bottomrule
\end{tabular}
\caption{Full-specification control ($n=5$ paired runs per cell). All exact
requirements are available from the first round. Root-local and root-history
are identical by design, so the table reports only the unique history and
lineage conditions.}
\label{tab:full-spec-chain}
\end{table}

\section{Statistical analysis and exploratory probe results}
\label{app:statistics}

\subsection{Directional decision rule}

For each full root-versus-lineage comparison, we calculate the lineage
advantage within each paired run and report its mean with a two-sided 95\%
paired-$t$ interval. The standard error uses the sample standard deviation of
the paired differences and the appropriate $t_{n-1}$ multiplier. This
small-sample correction is used for the $n=10$ primary benchmark comparisons,
the $n=5$ controlled-task cells and the $n=3$ supplementary strict-improvement comparisons. It does not widen an
interval when every paired difference is identical, as in the structured
extraction results.

With the practical floor $\delta=0.05$, a configuration is
\emph{depth-positive} when the lower endpoint of its interval exceeds
$\delta$, \emph{breadth-sufficient} when the upper endpoint is below $\delta$,
and \emph{inconclusive} otherwise. This rule asks whether the evidence lies
above or below a practically meaningful lineage advantage; it is not a test of
equivalence to zero.

For the three-arm word experiment, the same interval construction is applied
separately to $\Delta_{\mathrm{history}}$ and
$\Delta_{\mathrm{prompt}}$. We do not assign the directional labels to these
two contrasts: the first measures the benefit of cumulative feedback, and the
second is interpreted descriptively rather than as an equivalence test.

The practical floor was specified before the results were analyzed, whereas the
three-way descriptive classification was adopted after inspecting the results.
The $n=3$ supplementary intervals are especially uncertain, and even the
primary intervals should not be read as confirmatory population estimates. We
therefore report no population-level $p$-values.

\subsection{Probe inventory and denominators}

The main two-round probe analysis contains ten configurations under each model
tier: structured extraction, the $D=4$ word task, HotpotQA, HoVer, IFBench,
PUPA, MBPP, function calling, TOP-v2, and MASSIVE. Each configuration has one
probe run with $K=8$ proposals per batch. The probe is not repeated, so its
$g$ and $d$ values do not have confidence intervals. The thresholds
$\tau_g=0.05$ and $\tau_d=0.15$ are illustrative and were not calibrated on a
separate set of tasks.

Let $B$ be the best evaluation score available to the root branch and $L$ the
best score available to the descendant branch. The raw probe gap is
$g=L-B$. When $B<1$, the normalized gain is
$d=\max(0,g)/(1-B)$; when $B=1$, we set $d=0$. A configuration receives a
depth call when both $g\geq\tau_g$ and $d\geq\tau_d$; otherwise it receives a
breadth call.

The nine benchmark configurations use $n=10$ paired full runs,
with $A_c$ defined as the mean held-out score of lineage minus
root reset. The $D=4$ word task uses $n=5$ paired runs (seeds 0--4).
Its $A_c$ is the total three-arm contrast between lineage-history
and root-local, measuring the benefit of carrying feedback
information across rounds.

\begin{table}[h]
\centering
\small
\begin{tabular}{lccccc}
\toprule
Set & Total & Mid conclusive & Mid agreement & Frontier conclusive & Frontier agreement \\
\midrule
Structured extraction & 1 & 1 & 1 & 1 & 1 \\
$D=4$ word task & 1 & 1 & 1 & 1 & 1 \\
Other benchmarks & 8 & 6 & 5 & 6 & 6 \\
\midrule
All configurations & 10 & 8 & 7 & 8 & 8 \\
\bottomrule
\end{tabular}
\caption{Inventory for the exploratory two-round probe. Configurations whose
full-optimizer interval crosses the practical threshold are excluded from the
agreement counts. The ten configurations are used both to describe the probe
association and to count agreement; there is no calibration/test split.}
\label{tab:probe-inventory}
\end{table}

Table~\ref{tab:probe-full} reports all 20 probe results. Across the ten
configurations, the Pearson correlation between $g$ and the measured full-run
advantage is $0.79$ under both model tiers. The
effective number of independent task families is smaller than ten because some
tasks share evaluator structures and all tasks within a tier share the same
model pair.

\begin{table}[h]
\centering
\small
\resizebox{\linewidth}{!}{%
\begin{tabular}{llcccll}
\toprule
Configuration & Tier & $g$ & $d$ & $A_c$ [95\% CI] & Probe call & Agreement \\
\midrule
Structured extraction & mid & 0.250 & 1.000 & $+0.250$ $[+0.250,+0.250]$ & depth & yes \\
TOP-v2 & mid & 0.213 & 0.321 & $+0.217$ $[+0.163,+0.271]$ & depth & yes \\
MASSIVE & mid & 0.166 & 0.436 & $+0.207$ $[+0.142,+0.273]$ & depth & yes \\
Word task ($D=4$)$^\dagger$ & mid & 0.250 & 0.488 & $+0.738$ $[+0.716,+0.759]$ & depth & yes \\
HotpotQA & mid & 0.000 & 0.000 & $-0.002$ $[-0.019,+0.015]$ & breadth & yes \\
HoVer & mid & 0.050 & 0.250 & $+0.011$ $[-0.020,+0.042]$ & depth & no \\
IFBench & mid & 0.000 & 0.000 & $+0.015$ $[-0.025,+0.054]$ & breadth & inconclusive \\
PUPA & mid & 0.118 & 0.190 & $+0.047$ $[-0.023,+0.117]$ & depth & inconclusive \\
MBPP & mid & 0.000 & 0.000 & $+0.017$ $[+0.008,+0.025]$ & breadth & yes \\
Function calling & mid & 0.000 & 0.000 & $-0.001$ $[-0.009,+0.006]$ & breadth & yes \\
\midrule
Structured extraction & frontier & 0.250 & 1.000 & $+0.250$ $[+0.250,+0.250]$ & depth & yes \\
TOP-v2 & frontier & 0.162 & 0.342 & $+0.163$ $[+0.080,+0.246]$ & depth & yes \\
MASSIVE & frontier & 0.215 & 0.813 & $+0.169$ $[+0.114,+0.224]$ & depth & yes \\
Word task ($D=4$)$^\dagger$ & frontier & 0.250 & 0.333 & $+0.748$ $[+0.741,+0.754]$ & depth & yes \\
HotpotQA & frontier & 0.002 & 0.024 & $+0.008$ $[+0.000,+0.016]$ & breadth & yes \\
HoVer & frontier & 0.000 & 0.000 & $+0.030$ $[-0.014,+0.074]$ & breadth & inconclusive \\
IFBench & frontier & 0.000 & 0.000 & $-0.019$ $[-0.053,+0.016]$ & breadth & yes \\
PUPA & frontier & 0.004 & 0.013 & $+0.020$ $[+0.002,+0.037]$ & breadth & yes \\
MBPP & frontier & 0.000 & 0.000 & $-0.002$ $[-0.047,+0.043]$ & breadth & yes \\
Function calling & frontier & 0.030 & 0.268 & $+0.028$ $[-0.038,+0.094]$ & breadth & inconclusive \\
\bottomrule
\end{tabular}
}
\caption{All configurations in the exploratory two-round analysis. Each row
contains one $K=8$ probe run. Inconclusive full comparisons are excluded from
the agreement counts. $^\dagger$For the word task, $A_c$ is the mean
lineage-history minus root-local contrast.}
\label{tab:probe-full}
\end{table}

\subsection{No repeat-run stability estimate}
\label{app:probe-spread}

Each row in Table~\ref{tab:probe-full} is based on one probe run. We therefore
cannot estimate how often a new run on the same configuration would produce the
same breadth-or-depth call. A stochastic run can plausibly change the decision
when its statistics are close to either threshold. HoVer under the mid tier is
the clearest example: $g=0.050$ lies exactly at $\tau_g$. This lack of a
repeat-run stability estimate is one reason we treat the probe as exploratory
rather than as a validated routing method.

\subsection{GEPA strict-acceptance replication}

Table~\ref{tab:gepa-replication-ci} repeats the four GEPA reference tasks using
GEPA's stricter rule: a proposal enters the candidate pool only if its aggregate
score on the feedback minibatch is higher than its parent's score. The primary
accept-all design instead places every proposal in the pool. Both variants use
$n=10$ paired runs per task and tier.

The four-task mean lineage advantages under strict acceptance are $-0.006$ for
the mid tier and $+0.002$ for the frontier tier, supporting the conclusion that
the near-zero result on the GEPA reference suite is not caused by accepting all
proposals. Under the practical $+0.05$ rule, IFBench under the mid tier remains
inconclusive because its interval crosses the threshold. Structured extraction
also retains its $+0.250$ effect under strict acceptance in three supplementary
runs per tier. The corresponding MASSIVE estimates remain positive but are
inconclusive at $n=3$ (Table~\ref{tab:boundary-details}).

\begin{table}[h]
\centering
\small
\begin{tabular}{lcc}
\toprule
Task & DeepSeek-V4 (mid) $A_c$ [95\% CI] & GPT-5.6 (frontier) $A_c$ [95\% CI] \\
\midrule
HotpotQA & $-0.008$ $[-0.021,+0.004]$ & $-0.004$ $[-0.019,+0.011]$ \\
HoVer    & $-0.006$ $[-0.035,+0.023]$ & $+0.018$ $[-0.011,+0.047]$ \\
IFBench  & $+0.031$ $[+0.008,+0.053]$ & $-0.005$ $[-0.050,+0.040]$ \\
PUPA     & $-0.039$ $[-0.091,+0.013]$ & $-0.002$ $[-0.024,+0.020]$ \\
\midrule
Mean & $-0.006$ & $+0.002$ \\
\bottomrule
\end{tabular}
\caption{Replication of the GEPA reference-suite comparison under GEPA's
strict-improvement acceptance rule ($n=10$ paired runs per task and tier).}
\label{tab:gepa-replication-ci}
\end{table}

\subsection{Feedback-control follow-up: protocol and absolute scores}
\label{app:feedback-controls}

The follow-up uses seeds 0--9 on the paper's TOP-v2 alarm domain and MASSIVE alarm/weather/calendar subset, with the original mid-tier task/reflector pair, task reasoning disabled, reflector reasoning low, task temperature 0, and reflection temperature 1. The six arms cross root reset or GEPA Pareto lineage with first-failure, complete current-example, or matched reference-history feedback (\Cref{sec:feedback-controls}). Each seed shares its 12/12/100 train/validation/test split across all arms. Training minibatches contain three examples and follow the original eight-minibatch periodic schedule for nine usable proposal rounds. All proposals enter the candidate pool and validation selects the final prompt. Each arm has 174 logical optimization example evaluations; the initial-prompt test evaluation is shared and accounted for separately. We retain both initial and selected test predictions, but optimize only the original scalar score.

Complete feedback supplies format and all target components for the current training minibatch, regardless of whether an output parses. TOP-v2 records include top-level intent, slot multiset, and the full gold training parse; MASSIVE records include scenario, full fine-grained intent, and the full target. Native first-failure scoring is unchanged in all arms. The history reference accumulates its native training input/output/correction records across rounds, and root-history receives a byte-identical replay of that cumulative record at each round. Its own root rollouts do not enter reflection. Saved context and parent hashes verify matching; split checks ensure that validation and test examples do not enter reflection. This conditions the parent comparison on one policy's realized discovery path and does not create a deployable equal-cost root-only controller.

Task outputs retain the 50,000-token cap. Initial reflection limits are 8,000 tokens/90 seconds for MASSIVE and 16,000 tokens/180 seconds for TOP-v2, uniform across each task's six conditions. TOP-v2's initial limit was amended after original-limit pilots failed with empty reflections; those engineering arms are excluded from the comparison. A common recovery policy retries an empty length-limited reflection with identical input, doubling the cap up to 64,000 tokens and allowing up to 300 seconds; the initial limits are restored for the next logical proposal. Empty answers with a normal finish, or at the cap ceiling, permit at most two identical-input retries at the same limit. Task batches exceeding the original 15\% empty-response gate retry only blank items at most twice, with the candidate and input fixed; nonempty incorrect outputs are scored normally. Earlier healthy arms are retained where the recovery branches would not have been invoked. Logical budgets are matched, while physical calls, tokens, and retry costs can differ. Thus the follow-up is distinct from the original reflection protocol and is not an equal-dollar or equal-provider-call comparison.

\begin{table}[h]
\centering
\small
\begin{tabular}{llcccc}
\toprule
& & \multicolumn{2}{c}{Staged score} & \multicolumn{2}{c}{Full-target accuracy} \\
\cmidrule(lr){3-4}\cmidrule(lr){5-6}
Task & Reflection feedback & Root & Lineage & Root & Lineage \\
\midrule
MASSIVE & First failure & $0.728$ & $0.883$ & $0.411$ & $0.731$ \\
& Complete current & $0.832$ & $0.896$ & $0.621$ & $0.783$ \\
& Matched history & $0.941$ & $0.920$ & $0.856$ & $0.835$ \\
\midrule
TOP-v2 & First failure & $0.328$ & $0.602$ & $0.002$ & $0.144$ \\
& Complete current & $0.577$ & $0.687$ & $0.250$ & $0.406$ \\
& Matched history & $0.633$ & $0.573$ & $0.210$ & $0.034$ \\
\bottomrule
\end{tabular}
\caption{{Absolute final means for the mid-tier feedback-control follow-up ($n=10$ seeds, 100 test examples per selected prompt). Values are rounded; gaps and intervals in Table~\ref{tab:feedback-controls} use unrounded per-seed results. Full-target accuracy uses the existing output parser and normalized matching, rather than a new raw-format exact-match metric.}}
\label{tab:feedback-controls-absolute}
\end{table}

All 20 task/seed blocks complete the six-arm protocol (120 arm results). The saved audit recomputes both metrics from predictions and verifies nine usable proposals, matched logical evaluations and minibatches, root parents, train-only reflection, and identical cumulative history records. Lineage uses an edited parent in eight of nine rounds throughout; mean selected prompt depths are 4.7/3.0/3.7 for MASSIVE and 6.6/4.1/5.7 for TOP-v2 under first-failure/complete/history feedback, respectively. Immutable attempt records preserve 23 unsuccessful or superseded attempts, their errors, and recorded costs. The study manifest, amendments, per-seed results, prediction files, and audit summaries distinguish these attempts from the 120 final valid arm results. They do not recover missing attempt histories from the original archive.

Intervals use the paired-$t$ construction across the ten seeds. The first-failure-minus-complete contrast is computed within each seed before forming its interval, separately for staged score and full-target accuracy. These are descriptive seeded-run comparisons; overlapping test panels and one model pair limit generalization. They neither decompose the original benchmark effects nor establish equivalence under the reference-assisted history intervention.

\subsection{Absolute final scores}
\label{app:absolute-results}

Table~\ref{tab:absolute-scores} reports mean held-out final scores for the primary accept-all comparisons. Scores are computed from the same ten retained paired records used for each difference estimate. The {original} released full-run summaries do not preserve initial-prompt test scores; initial scores from the separate probe are not interchangeable with that missing baseline. Consequently, these data describe final performance rather than improvement over the initial prompt. The tasks use different evaluators, including shaped stage scores, so their absolute scores should not be compared as a common accuracy measure.

\begin{table}[h]
\centering
\small
\begin{tabular}{lcccc}
\toprule
& \multicolumn{2}{c}{Mid tier} & \multicolumn{2}{c}{Frontier tier} \\
\cmidrule(lr){2-3}\cmidrule(lr){4-5}
Task & Root reset & Lineage & Root reset & Lineage \\
\midrule
HotpotQA & $0.727$ & $0.725$ & $0.804$ & $0.812$ \\
HoVer & $0.712$ & $0.723$ & $0.803$ & $0.833$ \\
IFBench & $0.604$ & $0.619$ & $0.692$ & $0.673$ \\
PUPA & $0.430$ & $0.477$ & $0.686$ & $0.706$ \\
MBPP & $0.343$ & $0.359$ & $0.393$ & $0.391$ \\
Function calling & $0.909$ & $0.907$ & $0.877$ & $0.905$ \\
Structured extraction & $0.750$ & $1.000$ & $0.750$ & $1.000$ \\
TOP-v2 & $0.347$ & $0.564$ & $0.488$ & $0.650$ \\
MASSIVE & $0.701$ & $0.908$ & $0.753$ & $0.922$ \\
\bottomrule
\end{tabular}
\caption{Mean absolute final test scores from the primary accept-all comparisons ($n=10$ paired records per task and tier; 100 test examples per selected prompt). Reference-suite tasks use a nominal six-iteration setting per arm; the original additional benchmarks use eight.}
\label{tab:absolute-scores}
\end{table}

\section{Probe cost and candidate reuse}
\label{app:cost}

\subsection{Number of model calls}

Let $S$ and $M$ be the sizes of the selection and evaluation panels, $b$ the
number of feedback examples per reflection, and $K$ the number of proposals per
batch. Counting individual completions rather than batched API requests, the
two-round probe uses
\begin{equation}
N_{\mathrm{task}} = M + K(S+M) + 2KM + 3Kb
\end{equation}
task-model calls and $3K$ reflection-model calls. The four task-model terms are,
respectively, evaluation of the initial prompt; scoring the first-round
proposals on both panels; scoring the two second-round branches on the
evaluation panel; and collecting feedback for all three proposal batches.

For $K=8$, $S=M=20$, and $b=4$, one probe run makes 756 task-model calls and 24
reflection-model calls, or 780 calls in total. It generates 24 unique proposals:
eight shared first-round root revisions, eight additional root revisions, and
eight descendants. These counts apply to each of the ten reported
configurations under both model tiers.

Actual token use varies substantially by task. The structured-extraction probe
uses about 100{,}000 total tokens under the DeepSeek pair and 127{,}000 under
the GPT-5.6 pair; the latter cost approximately \$0.10 at the prices used for
the experiment. HotpotQA has much longer inputs: its GPT-5.6 probe uses about
1.35 million input tokens and costs approximately \$0.65. These figures cover
only the probe and exclude subsequent full optimization.

The probe therefore saves compute only if its routing decision avoids more
later search than the probe itself consumes. Its candidates could instead be
reused as the beginning of the subsequent optimization, reducing this overhead.

\section{Why the matched control matters}
\label{app:probe-validation}

A naive two-round comparison could generate $K$ root revisions and then $K$
descendants of the best first-round prompt. Any improvement would then be
confounded with the extra proposal batch. The matched probe adds a second batch
of $K$ root revisions and compares it with the $K$ descendants. Each branch can
therefore select among the initial prompt, the shared first-round revisions, and
its own second-round revisions.

\begin{table}[h]
\centering
\small
\begin{tabular}{lcccc}
\toprule
Task and model & Root ceiling & Descendant ceiling & $g$ & $d$ \\
\midrule
Structured-subtle, DeepSeek & 0.750 & 1.000 & $+0.250$ & 1.00 \\
Structured-subtle, GPT-5.6 & 0.750 & 1.000 & $+0.250$ & 1.00 \\
Structured-guessable, DeepSeek & 0.925 & 0.950 & $+0.025$ & 0.33 \\
Structured-guessable, GPT-5.6 & 0.963 & 0.975 & $+0.012$ & 0.33 \\
\bottomrule
\end{tabular}
\caption{Matched probe on the subtle and guessable structured-extraction
variants. Each branch has $2K$ proposals, of which the first $K$ are shared.}
\label{tab:matched-validation}
\end{table}

On the subtle variant, the additional root batch leaves the best score at
$0.75$, whereas the descendant batch reaches $1.0$ under both model tiers. On
the guessable variant, the raw gaps remain below $0.05$. Matching the second
proposal batch therefore rules out additional proposal count alone as the
explanation for the subtle variant's probe gap. Because the best prompts are
chosen on the probe evaluation panel, however, the reported ceilings remain
descriptive rather than held-out performance estimates.

\end{document}